\documentclass[11pt]{article}
\usepackage[margin=1in]{geometry}
\usepackage{times}
\usepackage[round]{natbib}
\usepackage[utf8]{inputenc}

\usepackage{amsmath,amsfonts,bm}

\def\eqref#1{equation~\ref{#1}}

\def\1{\bm{1}}

\DeclareMathAlphabet{\mathsfit}{\encodingdefault}{\sfdefault}{m}{sl}
\SetMathAlphabet{\mathsfit}{bold}{\encodingdefault}{\sfdefault}{bx}{n}

\usepackage{graphicx}
\usepackage{placeins}
\usepackage{float}
\usepackage{hyperref}
\usepackage{url}
\usepackage{graphicx}
\usepackage{booktabs}
\usepackage{subcaption}
\usepackage{wrapfig}
\usepackage{xcolor}
\newcommand{\rev}[1]{#1}
\newenvironment{compactequation}
{%
  \small
  \setlength{\abovedisplayskip}{6pt plus 1pt minus 1pt}%
  \setlength{\belowdisplayskip}{6pt plus 1pt minus 1pt}%
  \setlength{\abovedisplayshortskip}{4pt plus 1pt minus 1pt}%
  \setlength{\belowdisplayshortskip}{6pt plus 1pt minus 1pt}%
  \begin{equation}
}
{%
  \end{equation}
}
\title{Human Demonstrations and RL Data Yield Different Chunking Effectiveness: Activity Sparsity as a Key Indicator}

\author{Minzhe Guo\and Yubei Chen \and Junshan Zhang}

\begin{document}

\maketitle

\begin{abstract}
Action chunking has emerged as a promising technique for robotic learning, yet it remains unclear when an action-chunking policy can be more effective. \rev{Our extensive empirical studies reveal a human--RL gap: policies trained on human demonstrations perform well with moderate chunk sizes, whereas those trained on reinforcement learning (RL)-generated data often degrade as the chunk size increases, consistently across Diffusion Policy, ACT, and image-based policies. We identify activity sparsity, the extent to which action dimensions are inactive, as a key indicator of this gap: human datasets are sparser than RL-generated datasets, and sparser datasets yield more effective chunking. Finally, we explain why sparsity matters: in human data, inactive dimensions remain at zero over many steps as the state evolves, so a policy trained on such data replans nearly the same zeros and accumulates little open-loop error in them.}
\end{abstract}

\section{Introduction}

Action chunking has emerged as an important technique in imitation learning and robotic control~\citep{chi2023diffusionpolicy,zhao2023learning,zitkovich2023rt,team2024octo,kim2024openvla,black2024pi_0}. Rather than predicting a single action at each timestep, an action-chunking policy generates a sequence of future actions and executes some or all of that sequence before replanning. The effectiveness of this approach, however, varies substantially across settings. In some cases, policy performance is maintained or  improved as the chunk size increases from short to moderate horizons; in others, performance begins to degrade at relatively short horizons. This variability raises a fundamental question: under what conditions is action chunking most effective?

We investigate this question by  studying action chunking policies trained on different datasets under otherwise matched experimental settings, including the task and control interface. We find a pronounced human--RL gap in chunking effectiveness: when chunking configurations increase from small to moderate sizes, policies trained on human demonstrations generally maintain or improve their performance, whereas those trained on RL-generated data often degrade. We observe this pattern across robomimic~\citep{robomimic2021} Lift, Can, and Square settings under end-effector control, as well as Franka Kitchen~\citep{gupta2019relay} under joint-velocity control.

This human--RL gap motivates us to investigate which differences in the underlying behavior might help explain it. We compare several structural properties of the training data and identify activity sparsity as the strongest indicator of chunking effectiveness in our comprehensive analysis. We characterize activity sparsity using two complementary measures: Mean Inactive Dimensions (MID), which measures the average number of control dimensions with near-zero activity, and Hoyer sparsity~\citep{hoyer2004non}, which measures the relative concentration of activity across dimensions. Both measures exhibit consistently moderate-to-strong positive correlations with chunking effectiveness and distinguish datasets yielding high versus low chunking effectiveness across the evaluated tasks. The other tested properties do not receive comparable support from both analyses. We further find that human datasets generally exhibit higher activity sparsity than RL-generated datasets. These findings suggest that this structural difference may reflect behavioral structure that supports greater chunking effectiveness, helping explain the human--RL gap.

Our main contributions can be summarized as follows:
\begin{enumerate}
    \item We identify a human--RL gap in chunking effectiveness across multiple manipulation tasks and control interfaces: as chunking configurations increase from small to moderate sizes, policies trained on human demonstrations generally maintain or improve their performance, whereas those trained on RL-generated data often degrade.
    \item \rev{We show that the gap holds for Diffusion Policy, ACT, and image-based policies.}
    \item We identify activity sparsity as a key indicator of chunking effectiveness, receiving consistent support from both correlation and distinguishability analyses that the other tested properties do not.
    \item \rev{We propose that human activity sparsity reflects structural inactivity, in which certain action dimensions remain at zero over many steps as the state evolves, so an action chunking policy trained on such data replans nearly the same zeros. We support this mechanism by showing that the degradation stems mainly from longer open-loop execution rather than longer prediction, and that open-loop deviation accumulates far more slowly in such dimensions and in policies trained on human data.}
\end{enumerate}

\section{Human--RL Gap in Chunking Effectiveness: An Empirical Discovery}
\begin{figure*}[!htbp]
  \centering
  \includegraphics[width=\textwidth]{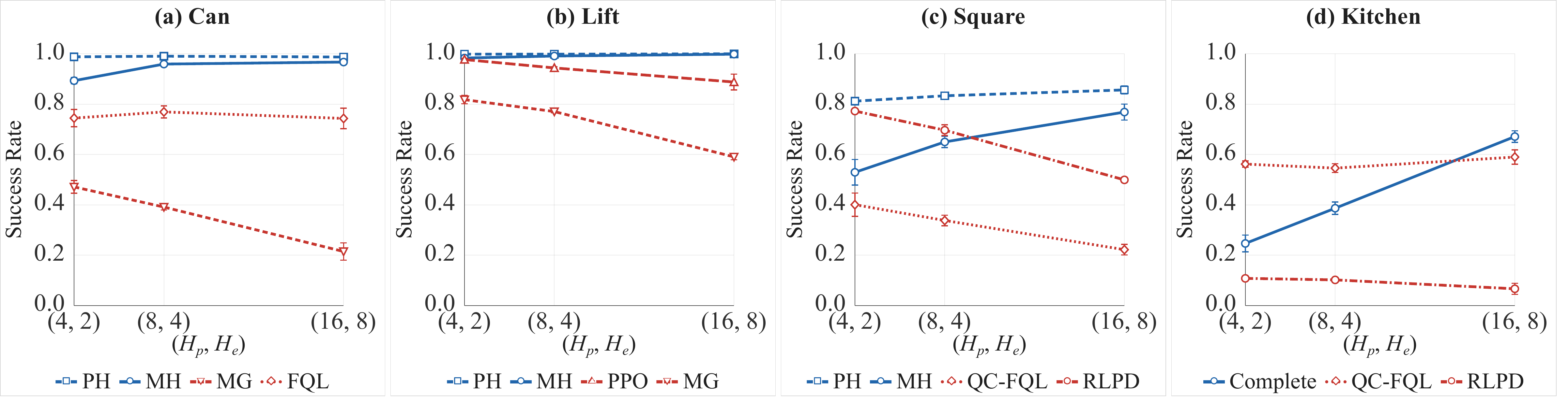}
  \caption{
Human demonstration datasets generally exhibit greater chunking effectiveness than RL-generated datasets.
Success rate is shown across action-chunking configurations $(H_p, H_e)$ on (a) Can, (b) Lift, (c) Square, and (d) Franka Kitchen.
Blue and red curves denote human and RL-generated datasets, respectively.
Points and error bars show the mean and standard deviation across three seeds, with each seed averaged over its last 10 evaluations.
}
  \label{fig:robomimic-trends}
\end{figure*}

In this study, we have carried out extensive experimental studies on the effectiveness of 
action chunking policies across multiple benchmarks. 
Specifically, 
we first  compare action chunking policies trained on three  Can datasets: Proficient-Human (PH) demonstrations, Multi-Human (MH) demonstrations, and Machine-Generated (MG) dataset, which contains trajectories generated by SAC~\citep{haarnoja2018soft} policies. Figure~\ref{fig:robomimic-trends}(a) shows that as the chunking configuration increases from $(4,2)$ to $(16,8)$, policies trained on PH and MH maintain or improve their performance, whereas the policy trained on MG exhibits substantial degradation. These observations motivate the hypothesis that policies trained on human demonstrations generally exhibit greater chunking effectiveness than those trained on RL-generated data.


We next investigate whether the human--RL gap in chunking effectiveness exhibits in other datasets and tasks. Interestingly, across the robomimic tasks (Figure~\ref{fig:robomimic-trends}(a)--(c)), we observe a consistent pattern: as $(H_p,H_e)$ increases from $(4,2)$ to $(16,8)$, policies trained on human demonstrations maintain or improve their success rates, whereas those trained on RL-generated data generally exhibit substantial performance drops. The only RL dataset for which performance remains approximately stable is FQL~\citep{park2025flow} on Can. We hypothesize that its objective, which encourages the RL policy to remain close to a BC policy trained on human demonstrations, may help prevent severe degradation.

We further examine whether this pattern extends to Franka Kitchen, which uses joint-velocity control rather than the end-effector control used in robomimic. As shown in Figure~\ref{fig:robomimic-trends}(d), the policy trained on the human Complete dataset improves substantially as $(H_p,H_e)$ increases from $(4,2)$ to $(16,8)$, whereas the policy trained on QC-FQL~\citep{li2025reinforcement} data remains approximately stable and the policy trained on RLPD~\citep{ball2023efficientonlinereinforcementlearning} data declines slightly. These results suggest that the human--RL gap in chunking effectiveness extends to a different control interface.

\rev{\paragraph{Beyond Diffusion Policy and low-dimensional observations.}
The gap is not specific to diffusion policies. ACT~\citep{zhao2023learning}, trained and evaluated under the same protocol, changes success from $(4,2)$ to $(16,8)$ by $+17.1$ and $+21.0$ percentage points on Can and Square MH, but by $-26.1$ and $-29.9$ percentage points on Can MG and Square RLPD (Appendix~\ref{app:act}). It also holds with image observations: a Diffusion Policy that observes two $84\times84$ camera views and proprioception changes success by $+7.7$ percentage points on Can MH but by $-29.8$ on Can MG, close to the low-dimensional results (Appendix~\ref{app:image}).}

\section{Activity Sparsity as a Key Indicator of Chunking Effectiveness}
\label{sec:indicator}
\begin{figure}[!htbp]
    \centering
    \includegraphics[width=0.88\linewidth]{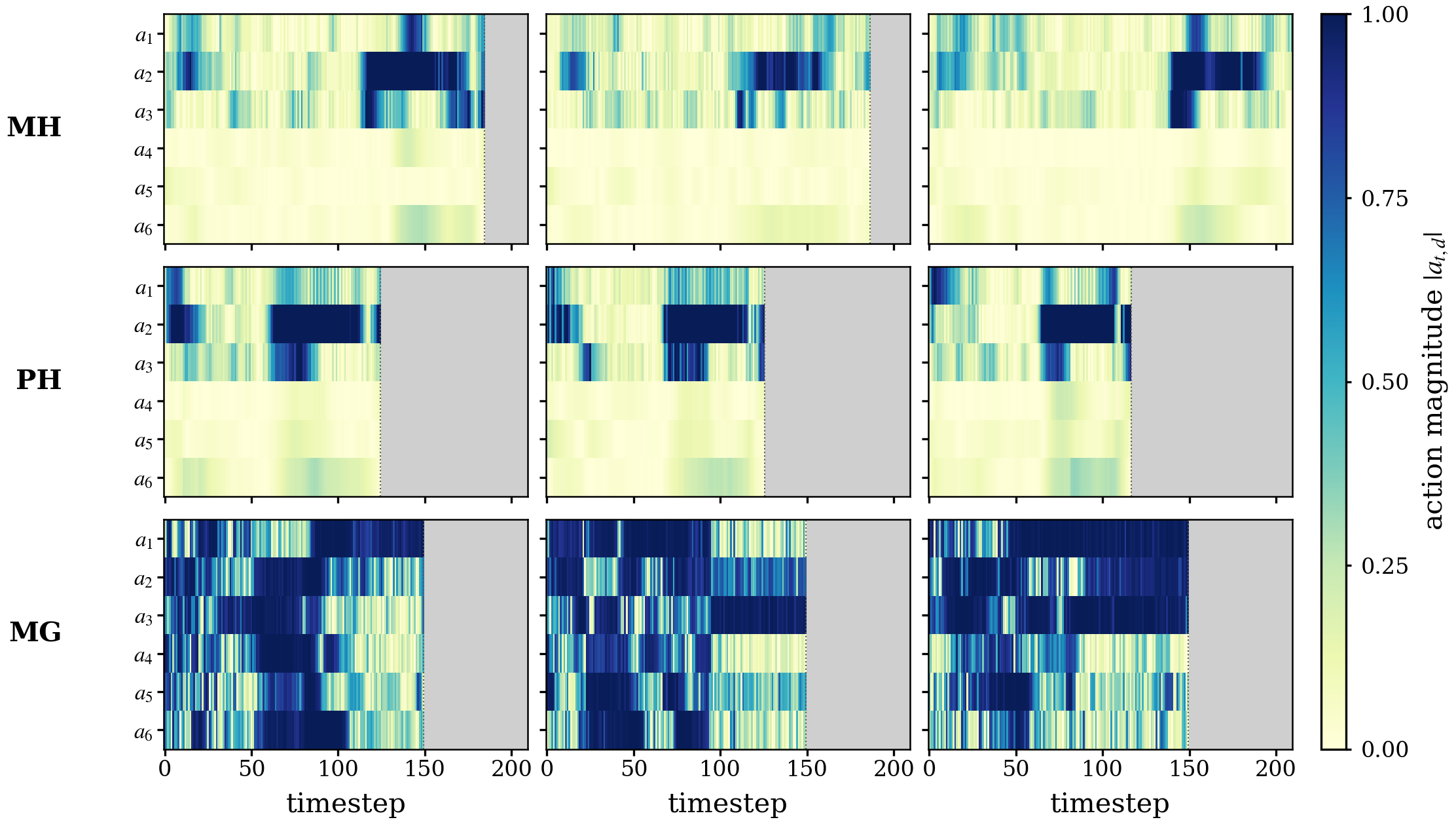}
    \caption{Human demonstrations exhibit visibly sparser action activity than machine-generated trajectories on Can.
We  plot $\lvert a_{t,d} \rvert$ for the six normalized end-effector delta-pose dimensions of action  trajectories, for MH, PH and MG(SAC) data samples. Clearly, 
MH and PH demos exhibit activity sparsity, whereas 
MG data exhibits more dense simultaneous activity across multiple dimensions. 
(Lighter colors indicate near-zero actions; gray denotes unused timesteps after trajectory termination.)
}
    \label{fig:heatmap}
\end{figure}

The human--RL gap identified in the previous section raises a natural question: which differences in the underlying behavior might explain this disparity? To investigate, we evaluate five structural properties of the training datasets as potential indicators of chunking effectiveness: activity sparsity, trajectory incoherence, trajectory diversity, temporal sparsity, and chunk-space complexity. Our consideration of activity sparsity is motivated by the sparser action patterns observed in Can human demonstrations(shown in figure~\ref{fig:heatmap}), which also yield greater chunking effectiveness. Prior work suggests that action chunking can better model pauses and behavioral variability in human demonstrations and improve temporal consistency~\citep{zhao2023learning,chi2023diffusionpolicy,liu2024bidirectional}. These findings motivate us to investigate whether temporal sparsity (the prevalence of pauses), trajectory diversity (variation across demonstrations), and trajectory incoherence (temporal action variation) also indicate differences in chunking effectiveness. We additionally consider chunk-space complexity based on the intuition that greater effective dimensionality of action-chunk variation may make longer action sequences harder to learn.

Across the evaluated tasks, our comprehensive analyses consistently identify activity sparsity as the strongest indicator, with greater activity sparsity generally associated with more effective chunking. None of the other properties receives comparable support across the  analyses. We further observe that human demonstration datasets generally exhibit greater activity sparsity than RL-generated datasets, suggesting that this structural distinction may help explain the observed human--RL gap.

The remainder of this section is organized as follows. We first introduce the structural properties and their quantification in subsection ~\ref{subsec:as-notion} and ~\ref{subsec:other-sp}, followed by the correlation and distinguishability analyses and robustness results in subsection ~\ref{subsec:SP2CE}. Finally, we investigate in depth the relation between activity sparsity between human and RL-generated datasets, and connect these findings to the human--RL gap in subsection ~\ref{subsec:implication-gap}.

In what follows, all structural metrics  are computed under the following action-space assumptions. Each trajectory $\tau \in \mathcal{D}$ contains $T_\tau$ action vectors $\mathbf{a}^{\tau}_t \in [-1,1]^D$, where $D$ is the number of action dimensions used in the analysis. Zero denotes no commanded motion along the corresponding dimension, while $-1$ and $1$ denote the maximum commands in the negative and positive directions, respectively.


\subsection{Notions of Activity Sparsity}
\label{subsec:as-notion}

To get a more concrete sense of activity sparsity, we depict in Figure~\ref{fig:heatmap} the action patterns in the Can setting. Notably, the MG dataset,  which exhibits low chunking effectiveness, contains substantial activity across many control dimensions simultaneously. In contrast, the PH and MH datasets, which exhibit high chunking effectiveness, show more near-zero action coordinates and activity concentrated in fewer dimensions. These observations motivate us to investigate activity sparsity as a potential indicator of chunking effectiveness.

In what follows, we characterize activity sparsity using two widely used methods: 1) the prevalence of near-zero activity dimensions, measured by Mean Inactive Dimensions (MID), and 2) the relative concentration of activity across dimensions, measured by Hoyer sparsity. 

\paragraph{Mean Inactive Dimensions (MID).}
MID measures the average number of action dimensions whose magnitudes fall below an inactivity threshold:
\begin{compactequation}
\mathrm{MID}(\mathcal{D}) =
\frac{1}{N_{\mathcal{D}}}
\sum_{\tau \in \mathcal{D}}
\sum_{t=1}^{T_\tau}
\sum_{d=1}^{D}
\mathbb{I}\!\left(\left|a^\tau_{t,d}\right| < \epsilon\right),
\qquad
N_{\mathcal{D}} = \sum_{\tau \in \mathcal{D}} T_\tau.
\end{compactequation}
Here, $\mathbb{I}(\cdot)$ is the indicator function and $\epsilon$ is the inactivity threshold. MID ranges from $0$ to $D$, with larger values indicating more inactive dimensions per timestep.

We use $\epsilon=0.05$ for all datasets. This choice is guided by a Gaussian-mixture analysis~\citep{dempster1977maximum} of absolute action values pooled in a dataset-balanced manner across the robomimic datasets. Using the six continuous end-effector motion dimensions, the analysis identifies a low-magnitude component with a fitted mean of approximately $0.05$. Details of the mixture fitting are provided in Appendix~\ref{app:gaussian-mixture}.

\paragraph{Hoyer sparsity.}
Hoyer sparsity measures the relative concentration of action magnitude across dimensions. Unlike MID, it does not require an inactivity threshold and is invariant to uniform rescaling of a nonzero action vector. For $\mathbf{a}\neq\mathbf{0}$, it is defined as

\begin{compactequation}
H(\mathbf{a}) =
\frac{\sqrt{D}-\lVert\mathbf{a}\rVert_1/\lVert\mathbf{a}\rVert_2}{\sqrt{D}-1}.
\end{compactequation}
The measure ranges from $0$, when all coordinates have equal absolute magnitude, to $1$, when only one coordinate is nonzero. We compute dataset-level Hoyer sparsity by averaging over action vectors whose $\ell_2$ norms exceed a numerical tolerance:
\begin{compactequation}
\bar{H}(\mathcal{D}) =
\frac{1}{|\mathcal{V}_{\mathcal{D}}|}
\sum_{(\tau,t)\in\mathcal{V}_{\mathcal{D}}}
H(\mathbf{a}^{\tau}_t),
\quad
\mathcal{V}_{\mathcal{D}} =
\left\{(\tau,t): \tau\in\mathcal{D},\ 1\leq t\leq T_\tau,\ \lVert\mathbf{a}^{\tau}_t\rVert_2>10^{-8}\right\}.
\end{compactequation}
Vectors with $\ell_2$ norm at or below $10^{-8}$ are excluded because the norm ratio is undefined at zero and numerically sensitive near zero.

\subsection{A Close Look at Other Structural Properties}
\label{subsec:other-sp}

For comparison, we also investigate four other potentially relevant properties of action structure: trajectory incoherence, trajectory diversity, temporal sparsity, and chunk-space complexity. These comparisons are used to determine whether activity sparsity offers stronger evidence as an indicator of chunking effectiveness than these alternative descriptions of the action data.

\rev{\emph{Trajectory incoherence} ($\bar{D}$) is the 8-step action difference normalized by the mean action magnitude. \emph{Trajectory diversity} (Dist.) is the mean pairwise distance between trajectories resampled to a common length. \emph{Temporal sparsity} (Pause) is the fraction of timesteps whose root-mean-square action magnitude is below $0.05$. \emph{Chunk-space complexity} (Rank) is the effective rank of the covariance of flattened 8-step action windows. Formal definitions are given in Appendix~\ref{app:other-metrics}.}

\subsection{From Structural Properties to Chunking effectiveness}
\label{subsec:SP2CE}

We examine the relation between action chunking effectiveness and these structural properties,  using two complementary analyses. Spearman correlation assesses how closely each property's metric ranks datasets according to the chunking effectiveness of policies trained on them. The distinguishability test assesses whether a separating value can distinguish datasets whose trained policies exhibit high versus low chunking effectiveness. Both analyses are conducted within each task, and we compare their results across tasks to identify which properties consistently indicate chunking effectiveness.

We quantify chunking effectiveness as the success-rate gain obtained by moderately increasing the action-chunking configuration from the smallest one supported by the policy. Let $\mathrm{SR}_{\mathcal{D}}(H_p,H_e)$ denote the success rate (in percent) of a policy trained on dataset $\mathcal{D}$ with prediction horizon $H_p$ and execution horizon $H_e$. With $k$ the smallest supported prediction horizon and $n>1$ controlling the size of the increase, we define
\begin{equation}
\Delta_{nk}(\mathcal{D}) = \mathrm{SR}_{\mathcal{D}}(nk,\,nk/2) - \mathrm{SR}_{\mathcal{D}}(k,\,k/2),
\end{equation}
measured in percentage points. For the diffusion policy implementation used in our experiments, $k=4$, giving the baseline configuration $(H_p,H_e)=(4,2)$. We operationalize a moderate increase using $n\in\{2,4\}$, which gives $\Delta_{8}=\mathrm{SR}(8,4)-\mathrm{SR}(4,2)$ and $\Delta_{16}=\mathrm{SR}(16,8)-\mathrm{SR}(4,2)$; we omit the subscript $\mathcal{D}$ when the dataset is clear from context. The main text uses $\Delta_{16}$, while Appendix~\ref{app:CE instantiation sensitivity} reports results for $\Delta_{8}$.

We classify a dataset as having high chunking effectiveness if $\Delta_{nk}\geq -0.5$ percentage points and low chunking effectiveness otherwise, so that near-zero negative changes are treated as approximately unchanged performance rather than assigned to the low-effectiveness category.

\paragraph{Spearman Correlation Test}

\begin{table}[!htbp]
\centering
\caption{Within-task Spearman $\rho$ of each metric with $\Delta_{16}$.
$n$ is the number of datasets.
Average is the unweighted mean across tasks.
Bold marks the largest absolute correlation in each row, including ties.}
\label{tab:spearman-metrics}
\setlength{\tabcolsep}{3.5pt}
\small
\begin{tabular}{@{}lccccccc@{}}
\toprule
Task & $n$ & MID & Hoyer & $\bar{D}$ & Dist. & Pause & Rank \\
\midrule
Lift     & 4 & $+0.80$ & $+0.60$ & $+0.40$ & $-0.60$ & $\mathbf{+0.95}$ & $-0.60$ \\
Can      & 4 & $+0.80$ & $\mathbf{+1.00}$ & $-0.20$ & $-0.20$ & $+0.80$ & $-0.20$ \\
Square   & 4 & $\mathbf{+1.00}$ & $+0.80$ & $-0.20$ & $\mathbf{-1.00}$ & $+0.80$ & $-0.20$ \\
Kitchen  & 3 & $\mathbf{+1.00}$ & $\mathbf{+1.00}$ & $-0.50$ & $-0.50$ & $\mathbf{+1.00}$ & $\mathbf{-1.00}$ \\
\midrule
Average  &   & $\mathbf{+0.90}$ & $+0.85$ & $-0.12$ & $-0.57$ & $+0.89$ & $-0.50$ \\
\bottomrule
\end{tabular}
\end{table}
Table~\ref{tab:spearman-metrics} shows that MID achieves the highest average Spearman correlation with $\Delta_{16}$ across tasks ($0.90$), followed closely by the pause ratio ($0.89$) and Hoyer sparsity ($0.85$). Both activity sparsity measures and the pause ratio exhibit positive correlations in every evaluated task, suggesting that activity sparsity and temporal sparsity are informative indicators of chunking effectiveness.

However, strong rank correlation does not necessarily imply that a metric can distinguish datasets whose trained policies exhibit high versus low chunking effectiveness. For example, a dataset yielding low chunking effectiveness may have a higher sparsity value than one yielding high chunking effectiveness, even when the overall correlation is positive. To complement the ranking analysis, we therefore conduct a distinguishability test that checks whether a separating value can distinguish these two groups.

\paragraph{Distinguishability Test}
\begin{table}[t]
\centering
\caption{Per-dataset \(\Delta_{16}\) (pp) and structural metrics.
MID and Hoyer measure activity sparsity.
$\bar{D}$, Dist., Pause, and Rank measure trajectory incoherence, trajectory diversity, temporal sparsity, and chunk-space complexity, respectively.
Arrows indicate successful separation directions; bold values mark the corresponding separation value.}
\label{tab:structural-metrics}
\setlength{\tabcolsep}{1.5pt}
\resizebox{\linewidth}{!}{%
\begin{tabular}{@{}c@{\hspace{6pt}}c@{}}
\begin{tabular}[t]{@{}lccccccc@{}}
\multicolumn{8}{c}{(a) Lift} \\
\toprule
Dataset & $\Delta_{16}$ & MID$^{\uparrow}$ & Hoyer$^{\uparrow}$ & \(\bar{D}\) & Dist.$^{\downarrow}$ & Pause$^{\uparrow}$ & Rank$^{\downarrow}$ \\
\midrule
MH  & $+1.5$ & 3.60 & \textbf{0.53} & 0.99 & \textbf{0.35} & 0.19 & \textbf{8.04} \\
PH  & $+0.1$ & \textbf{2.78} & 0.57 & 0.92 & 0.32 & \textbf{0.03} & 4.04 \\
PPO & $-8.9$ & 0.10 & 0.09 & 1.22 & 2.12 & 0.00 & 31.41 \\
MG  & $-22.7$ & 0.17 & 0.15 & 0.73 & 1.80 & 0.00 & 15.72 \\
\bottomrule
\end{tabular}
&
\begin{tabular}[t]{@{}lccccccc@{}}
\multicolumn{8}{c}{(b) Can} \\
\toprule
Dataset & $\Delta_{16}$ & MID$^{\uparrow}$ & Hoyer$^{\uparrow}$ & \(\bar{D}^{\downarrow}\) & Dist.$^{\downarrow}$ & Pause$^{\uparrow}$ & Rank$^{\downarrow}$ \\
\midrule
MH  & $+7.4$ & 2.94 & 0.52 & \textbf{0.77} & \textbf{0.54} & 0.11 & \textbf{4.39} \\
PH  & $-0.1$ & \textbf{1.91} & 0.49 & 0.73 & 0.54 & \textbf{0.03} & 3.68 \\
FQL & $-0.1$ & 2.46 & \textbf{0.43} & 0.53 & 0.37 & 0.07 & 3.03 \\
MG  & $-25.7$ & 0.22 & 0.18 & 0.78 & 1.69 & 0.00 & 11.08 \\
\bottomrule
\end{tabular}
\end{tabular}%
}

\vspace{0.8em}

\resizebox{\linewidth}{!}{%
\begin{tabular}{@{}c@{\hspace{6pt}}c@{}}
\begin{tabular}[t]{@{}lccccccc@{}}
\multicolumn{8}{c}{(c) Square} \\
\toprule
Dataset & $\Delta_{16}$ & MID$^{\uparrow}$ & Hoyer$^{\uparrow}$ & \(\bar{D}\)  & Dist.$^{\downarrow}$ & Pause & Rank \\
\midrule
MH     & $+23.9$ & 3.16 & \textbf{0.49} & 0.95 & 0.50 & 0.12 & 5.95 \\
PH     & $+4.5$ & \textbf{2.49} & 0.50 & 0.88 & \textbf{0.58} & 0.01 & 4.42 \\
QC-FQL & $-17.9$ & 2.09 & 0.43 & 0.72 & 0.60 & 0.02 & 3.95 \\
RLPD   & $-27.3$ & 0.24 & 0.18 & 1.25 & 1.93 & 0.00 & 25.68 \\
\bottomrule
\end{tabular}
&
\begin{tabular}[t]{@{}lccccccc@{}}
\multicolumn{8}{c}{(d) Kitchen} \\
\toprule
Dataset & $\Delta_{16}$ & MID$^{\uparrow}$ & Hoyer$^{\uparrow}$ & \(\bar{D}^{\downarrow}\)& Dist.$^{\downarrow}$ & Pause & Rank$^{\downarrow}$ \\
\midrule
Complete & $+42.5$ & 2.50 & 0.37 & \textbf{1.03} & \textbf{0.53} & 0.00 & 6.79 \\
QC-FQL   & $+2.8$ & \textbf{2.21} & \textbf{0.30} & 0.89 & 0.39 & 0.00 & \textbf{12.71} \\
RLPD     & $-4.1$ & 0.44 & 0.19 & 1.27 & 1.74 & 0.00 & 53.55 \\
\bottomrule
\end{tabular}
\end{tabular}%
}
\end{table}

We consider both possible directions: higher metric values may indicate greater chunking effectiveness, or lower values may do so. For the higher-is-better direction, we select the smallest metric value $x$ among datasets yielding high chunking effectiveness and check whether all datasets yielding low chunking effectiveness have metric values strictly below $x$. For the lower-is-better direction, we select the largest metric value $x$ among datasets yielding high chunking effectiveness and check whether all datasets yielding low chunking effectiveness have values strictly above $x$. A metric passes the distinguishability test if a separating value exists within every task under the same direction.

Table~\ref{tab:structural-metrics} shows that MID and Hoyer sparsity pass the test in the higher-is-better direction, while trajectory diversity passes in the lower-is-better direction. The remaining metrics fail to consistently separate the two groups across tasks. In particular, the pause ratio fails on Square and Kitchen despite its strong correlations with chunking effectiveness.

\paragraph{Summary and Robustness.}
The two analyses identify activity sparsity as a key indicator of chunking effectiveness among the tested structural properties. Both sparsity measures exhibit strong positive correlations and consistently distinguish the two groups across the evaluated tasks. In contrast, trajectory diversity consistently separates the groups but exhibits significantly weaker correlations overall, whereas temporal sparsity shows comparable correlation strength but does not consistently distinguish them. Repeating both analyses using $\Delta_{8}=\mathrm{SR}(8,4)-\mathrm{SR}(4,2)$ supports the same overall conclusion, suggesting that our findings are not specific to the $(16,8)$ configuration (Appendix~\ref{app:CE instantiation sensitivity}). \rev{Pooling all 15 datasets after removing each task's mean, MID also correlates with $\Delta_{16}$ at Pearson $r=0.76$ (exact within-task permutation test, $p<10^{-4}$; Appendix~\ref{app:pooled}).}

\subsection{Implications for the Human--RL Gap}
\label{subsec:implication-gap}

Having identified activity sparsity as a consistent indicator of chunking effectiveness, we return to the human--RL gap. Table~\ref{tab:structural-metrics} shows that human datasets generally exhibit higher activity sparsity than RL-generated datasets under both MID and Hoyer sparsity. On Lift, Square, and Kitchen, human datasets have higher values under both measures than all evaluated RL-generated datasets. The pattern also largely holds on Can, although FQL has a higher MID than PH.

These differences connect the preceding analyses to the human--RL gap: higher activity sparsity indicates greater chunking effectiveness, and human demonstrations generally exhibit higher activity sparsity. These findings suggest that the higher activity sparsity in human demonstrations may reflect underlying behavioral structure that supports greater chunking effectiveness, helping explain the human--RL gap.

\rev{\section{Why Activity Sparsity Matters: Structural Inactivity}
\label{subsec:mechanism}
We propose that high activity sparsity in human data reflects \emph{structural inactivity}: inactive dimensions tend to remain at zero for many consecutive steps while the state evolves. An action chunking policy trained on such data learns that these dimensions remain inactive under such state changes, so replanning from the updated state yields nearly the same zeros as the open-loop plan, and open-loop execution accumulates little error in them. In RL-generated data, almost no dimension remains inactive for a whole chunk, and the policy learns actions that respond to state changes. As the chunk proceeds, the open-loop plan therefore increasingly deviates from the actions that replanning would yield, so open-loop execution accumulates larger errors and success declines as $H_e$ increases. Beyond the association in Section~\ref{subsec:SP2CE}, three lines of evidence support this mechanism.

\paragraph{Evidence 1: structural inactivity in the data.} In the human datasets, $69$--$82\%$ of inactive entries belong to a dimension that stays inactive for at least one full chunk (8 consecutive steps), whereas in the MG, PPO, and RLPD datasets none do (Table~\ref{tab:mechanism}; all datasets in Appendix~\ref{app:mechanism}).

\paragraph{Evidence 2: execution rather than prediction.} The mechanism predicts that the loss comes mainly from executing more actions open-loop rather than from predicting further ahead. Since increasing $(H_p,H_e)$ lengthens both, we separate them by additionally training $(16,2)$ and $(16,4)$ on the two RL datasets with the largest drops (Table~\ref{tab:decouple}). Predicting 16 actions while executing only 2 causes only a small loss, whereas executing more of the chunk open-loop accounts for most of the drop ($74\%$ on Can and $93\%$ on Square).

\paragraph{Evidence 3: open-loop deviation in rollouts.} The mechanism also predicts that open-loop deviation grows faster for policies trained on dense data and stays small in structurally inactive dimensions. We roll out policies with $(H_p,H_e)=(16,8)$ and, at every executed step, draw 8 fresh plans from the current state without executing them. We measure the deviation $d_k$ between the executed action and these replans at open-loop step $k$. Since $d_0$ reflects only sampling randomness, we report the growth of $d_k$ from $k=0$ to $k=7$. It grows much faster for policies trained on dense RL data, also relative to action magnitude (Table~\ref{tab:mechanism}). Within the same policy, dimensions that stay at zero deviate about $7$--$8\times$ less than dimensions that are only briefly near zero, although both execute near-zero actions, so the effect comes from structural inactivity rather than action magnitude.}

\begin{table}[!htbp]
\centering
\caption{\rev{Decoupling prediction and execution horizons on the two RL datasets with the largest drops. Success rate (\%), mean $\pm$ std over three seeds. The last two rows decompose the total drop from $(4,2)$ to $(16,8)$ (percentage points and share).}}
\label{tab:decouple}
\small
\begin{tabular}{lcc}
\toprule
$(H_p,H_e)$ & Can, MG (SAC) & Square, RLPD \\
\midrule
$(4,2)$  & $47.1 \pm 2.5$ & $77.3 \pm 0.9$ \\
$(16,2)$ & $40.3 \pm 0.3$ & $75.3 \pm 0.3$ \\
$(16,4)$ & $29.2 \pm 1.2$ & $67.5 \pm 1.5$ \\
$(16,8)$ & $21.5 \pm 3.4$ & $49.9 \pm 1.0$ \\
\midrule
Longer prediction: $(4,2)\to(16,2)$ & $-6.8$ ($26\%$) & $-2.0$ ($7\%$) \\
Longer execution: $(16,2)\to(16,8)$ & $-18.8$ ($74\%$) & $-25.4$ ($93\%$) \\
\bottomrule
\end{tabular}
\end{table}

\begin{table}[!htbp]
\centering
\caption{\rev{Structural inactivity and open-loop deviation. \emph{Inactive for a full chunk}: share of inactive entries whose dimension stays inactive for at least 8 steps. \emph{Growth}: increase in $d_k$ from $k=0$ to $k=7$, also divided by the mean action norm. Last two columns: per-dimension deviation ($k\geq1$) for dimensions that stay at zero for a full chunk and that are near zero for fewer than 4 steps. Rollouts with $(H_p,H_e)=(16,8)$, 50 episodes, one model per dataset.}}
\label{tab:mechanism}
\small
\setlength{\tabcolsep}{4pt}
\resizebox{\linewidth}{!}{%
\begin{tabular}{lccccc}
\toprule
 & Data & \multicolumn{2}{c}{Open-loop deviation} & \multicolumn{2}{c}{Per-dimension deviation} \\
\cmidrule(lr){2-2}\cmidrule(lr){3-4}\cmidrule(lr){5-6}
Policy (training data) & Inactive for a full chunk & Growth & Growth / $\lVert a\rVert$ & Stays at zero & Briefly near zero \\
\midrule
Can, MH (human)      & $81\%$ & $0.08$ & $0.16$ & $0.008$ & $0.067$ \\
Can, MG (SAC)        & $0\%$  & $0.80$ & $0.58$ & never occurs & $0.366$ \\
Square, MH (human)   & $81\%$ & $0.08$ & $0.23$ & $0.009$ & $0.067$ \\
Square, RLPD         & $0\%$  & $1.20$ & $0.98$ & never occurs & $0.363$ \\
\bottomrule
\end{tabular}%
}
\end{table}

\section{Related Work}
\vspace{-0.5em}
\paragraph{Action Chunking in Sequential Decision Making.}

Action chunking is widely used in imitation learning and robotic control~\citep{fu2024mobile,zhao2024aloha}. Methods such as ACT and Diffusion Policy generate sequences of future actions rather than predicting each action independently~\citep{zhao2023learning,chi2023diffusionpolicy}. Generalist robot policies and vision-language-action models, including Octo and $\pi_0$, also adopt action-chunking architectures~\citep{team2024octo,black2024pi_0,liu2025rdt,kim2025fine}. Subsequent work improves how action chunks are generated and executed. Bidirectional Decoding uses backward coherence and forward contrast to balance temporal consistency with responsiveness to new observations~\citep{liu2024bidirectional}, while real-time and asynchronous execution methods address inference latency~\citep{black2025real,shukor2025smolvla}. Action chunking has also been extended to reinforcement learning: Q-chunking operates in a chunked action space to support temporally coherent exploration and multi-step value learning~\citep{li2025reinforcement}.
\vspace{-1em}
\paragraph{Understanding the Effectiveness of Action Chunking.}
Recent work investigates the mechanisms and limitations of action chunking. Zhang et al.~\citep{zhang2026action} provide a control-theoretic account of how action chunking and exploratory data collection can mitigate compounding errors under appropriate stability conditions. Lazzati et al.~\citep{lazzati2026does} investigate mechanisms including non-Markovian expressivity, delayed observations, and implicit ensembling, and examine whether demonstrator non-Markovianity predicts the gains of action chunking over single-step policies. Other analyses examine multimodal modeling failures in behavioral cloning~\citep{mazza2026understanding} and the role of data consistency in action-chunking Q-learning~\citep{li2026decoupled}. Our work complements these perspectives by examining how training datasets differ in their support for increasing chunking configurations from small to moderate sizes, focusing on activity sparsity and how it shapes open-loop execution.

\vspace{-0.5em}
\section{Conclusion}
We study when action-chunking policies are more effective. Across multiple tasks and control interfaces, we identify a human--RL gap: policies trained on human demonstrations generally maintain or improve their performance, whereas those trained on RL-generated data often degrade\rev{, for Diffusion Policy, ACT, and image-based policies alike}. We identify activity sparsity as a key indicator of chunking effectiveness: two complementary measures consistently separate datasets with high and low chunking effectiveness and correlate positively with it within the evaluated tasks. \rev{We attribute the role of activity sparsity to structural inactivity, which is consistent with the degradation stemming mainly from longer open-loop execution and is confirmed directly in rollouts.} \rev{Our experiments are in simulation, and other action representations and teleoperation interfaces, planner-generated data, and real robots remain to be tested.}

\newpage

\section*{Reproducibility Statement}
\rev{All experiments are in simulation. Appendix~\ref{app:experimental_details} specifies the policy architecture, observation and action setup, optimizer and training schedule, rollout evaluation protocol, seeds, and the aggregation used for all reported success rates. Appendix~\ref{app:dataset_details} describes how every human and RL-generated dataset is obtained, including the RL training codebases and the successful-trajectory collection protocol. The structural metrics are defined in Section~\ref{subsec:as-notion}, Section~\ref{subsec:other-sp}, and Appendix~\ref{app:other-metrics}.}

\section*{AI use statement}
In this work,  we did not use generative AI tools for helping develop theoretical models or conceptual frameworks, constructing mathematical claims, proposing hypotheses, designing research methodology or experiments. We used generative AI tools to assist with literature search and summarization, modifying figures, editing code, and organizing and polishing the paper. We have carefully reviewed all AI-assisted work, including checking summarized related work for potential hallucinations and verifying AI-generated code for correctness. We take responsibility for the final content of this work, including text, claims or artifacts produced with the aid of generative AI.

\clearpage
\bibliography{iclr2027_conference}
\bibliographystyle{plainnat}

\newpage
\appendix

\section{Gaussian-mixture analysis of action magnitudes.}
\label{app:gaussian-mixture}

We analyzed the first six continuous end-effector motion dimensions of
the RoboMimic action vectors and excluded the sign-based gripper
dimension. For each selected action component, we considered its
magnitude
\[
x_{t,j} = |a_{t,j}|, \qquad j \in \{1,\ldots,6\}.
\]
To prevent datasets with more timesteps from dominating the fit, we
constructed a dataset-balanced pool by sampling the same number of
timesteps from each dataset. All six selected dimensions were then
assigned equal weight.

We fitted a two-component univariate Gaussian mixture model to the
pooled action magnitudes:
\[
p(x)
=
\pi_0\,\mathcal{N}(x;\mu_0,\sigma_0^2)
+
\pi_1\,\mathcal{N}(x;\mu_1,\sigma_1^2),
\qquad
\pi_0+\pi_1=1,
\]
where the component with the smaller mean was designated as the
low-magnitude component. The fitted parameters were
\[
\pi_0 = 0.523,\qquad
\mu_0 = 0.0515,\qquad
\sigma_0 = 0.0451,
\]
for the low-magnitude component, and
\[
\pi_1 = 0.477,\qquad
\mu_1 = 0.5886,\qquad
\sigma_1 = 0.3212,
\]
for the broader active component. Thus, the center of the fitted
low-magnitude component was approximately \(0.05\). Because a Gaussian
distribution is symmetric, its model-implied median is equal to its
mean; nevertheless, \(0.0515\) is reported here as the fitted component
mean rather than as an empirical median.

This analysis was used only to motivate \(0.05\) as a candidate
low-command threshold. Threshold sensitivity is evaluated independently over a prespecified range.

\section{Sensitivity to $\Delta_{8}$ }
\label{app:CE instantiation sensitivity}

As discussed in \ref{subsec:SP2CE}, we additionally evaluate the same measure of chunking effectiveness under a smaller configuration increase, from $(4,2)$ to $(8,4)$, to assess sensitivity of our claim that activity sparsity is a key indicator to chunking effectiveness. 

\paragraph{Spearman Correlation Test}

\begin{table}[H]
\centering
\caption{Within-task Spearman $\rho$ of each metric with $\Delta_{8}=\mathrm{SR}(8,4)-\mathrm{SR}(4,2)$.
$n$ is the number of datasets.
Average is the unweighted mean across tasks.
Bold marks the largest absolute correlation in each row, including ties.}
\label{tab:spearman-metrics-chunk8}
\begin{tabular}{@{}lccccccc@{}}
\toprule
Task & $n$ & MID & Hoyer & $\bar{D}$ & Dist. & Pause & Rank \\
\midrule
Lift     & 4 & $+0.80$ & $+0.60$ & $+0.40$ & $-0.60$ & $\mathbf{+0.95}$ & $-0.60$ \\
Can      & 4 & $\mathbf{+1.00}$ & $+0.80$ & $-0.40$ & $-0.40$ & $\mathbf{+1.00}$ & $-0.40$ \\
Square   & 4 & $\mathbf{+1.00}$ & $+0.80$ & $-0.20$ & $\mathbf{-1.00}$ & $+0.80$ & $-0.20$ \\
Kitchen  & 3 & $\mathbf{+0.50}$ & $\mathbf{+0.50}$ & $\mathbf{+0.50}$ & $\mathbf{+0.50}$ & $\mathbf{+0.50}$ & $\mathbf{-0.50}$ \\
\midrule
Average  &   & $\mathbf{+0.82}$ & $+0.67$ & $+0.08$ & $-0.38$ & $+0.81$ & $-0.42$ \\
\bottomrule
\end{tabular}%
\end{table}

Table~\ref{tab:spearman-metrics-chunk8} shows that MID, Pause,and Hoyer has moderate to strong correlation strength, with value ranging from 0.5 to 0.1. This suggests that both activity sparsity and temporal sparsity can indicate chunking effectiveness under $\Delta_{\mathrm{chunk}8}$.

\paragraph{Distinguishability Test}
\begin{table}[H]
\centering
\caption{Per-dataset \(\Delta_{8}\) (pp) and structural metrics.
MID and Hoyer measure activity sparsity.
$\bar{D}$, Dist., Pause, and Rank measure trajectory incoherence, trajectory diversity, temporal sparsity, and chunk-space complexity, respectively.
Arrows indicate successful separation directions; bold values mark the corresponding separation value.}
\label{tab:structural-metrics-chunk8}
\setlength{\tabcolsep}{1.5pt}
\resizebox{\linewidth}{!}{%
\begin{tabular}{@{}c@{\hspace{6pt}}c@{}}
\begin{tabular}[t]{@{}lccccccc@{}}
\multicolumn{8}{c}{(a) Lift} \\
\toprule
Dataset & $\Delta_{8}$ & MID$^{\uparrow}$ & Hoyer$^{\uparrow}$ & \(\bar{D}\) & Dist.$^{\downarrow}$ & Pause$^{\uparrow}$ & Rank$^{\downarrow}$ \\
\midrule
MH  & $+0.8$ & 3.60 & \textbf{0.53} & 0.99 & \textbf{0.35} & 0.19 & \textbf{8.04} \\
PH  & $+0.0$ & \textbf{2.78} & 0.57 & 0.92 & 0.32 & \textbf{0.03} & 4.04 \\
PPO & $-3.3$ & 0.10 & 0.09 & 1.22 & 2.12 & 0.00 & 31.41 \\
MG  & $-4.7$ & 0.17 & 0.15 & 0.73 & 1.80 & 0.00 & 15.72 \\
\bottomrule
\end{tabular}
&
\begin{tabular}[t]{@{}lccccccc@{}}
\multicolumn{8}{c}{(b) Can} \\
\toprule
Dataset & $\Delta_{8}$ & MID$^{\uparrow}$ & Hoyer$^{\uparrow}$ & \(\bar{D}^{\downarrow}\)& Dist.$^{\downarrow}$ & Pause$^{\uparrow}$ & Rank$^{\downarrow}$ \\
\midrule
MH  & $+6.6$ & 2.94 & 0.52 & \textbf{0.77} & \textbf{0.54} & 0.11 & \textbf{4.39} \\
FQL & $+2.5$ & 2.46 & \textbf{0.43} & 0.53 & 0.37 & 0.07 & 3.03 \\
PH  & $+0.3$ & \textbf{1.91} & 0.49 & 0.73 & \textbf{0.54} & \textbf{0.03} & 3.68 \\
MG  & $-8.0$ & 0.22 & 0.18 & 0.78 & 1.69 & 0.00 & 11.08 \\
\bottomrule
\end{tabular}
\end{tabular}%
}

\vspace{0.8em}

\resizebox{\linewidth}{!}{%
\begin{tabular}{@{}c@{\hspace{6pt}}c@{}}
\begin{tabular}[t]{@{}lccccccc@{}}
\multicolumn{8}{c}{(c) Square} \\
\toprule
Dataset & $\Delta_{8}$ & MID$^{\uparrow}$ & Hoyer$^{\uparrow}$ & \(\bar{D}\) & Dist.$^{\downarrow}$ & Pause & Rank \\
\midrule
MH     & $+12.1$ & 3.16 & \textbf{0.49} & 0.95 & 0.50 & 0.12 & 5.95 \\
PH     & $+2.1$ & \textbf{2.49} & 0.50 & 0.88 & \textbf{0.58} & 0.01 & 4.42 \\
QC-FQL & $-6.3$ & 2.09 & 0.43 & 0.72 & 0.60 & 0.02 & 3.95 \\
RLPD   & $-7.6$ & 0.24 & 0.18 & 1.25 & 1.93 & 0.00 & 25.68 \\
\bottomrule
\end{tabular}
&
\begin{tabular}[t]{@{}lccccccc@{}}
\multicolumn{8}{c}{(d) Kitchen} \\
\toprule
Dataset & $\Delta_{8}$ & MID$^{\uparrow}$ & Hoyer$^{\uparrow}$ & \(\bar{D}\)& Dist. & Pause & Rank$^{\downarrow}$ \\
\midrule
Complete & $+14.0$ & \textbf{2.50} & \textbf{0.37} & 1.03 & 0.53 & 0.00 & \textbf{6.79} \\
RLPD     & $-0.6$ & 0.44 & 0.19 & 1.27 & 1.74 & 0.00 & 53.55 \\
QC-FQL   & $-1.6$ & 2.21 & 0.30 & 0.89 & 0.39 & 0.00 & 12.71 \\
\bottomrule
\end{tabular}
\end{tabular}%
}
\end{table}

Table~\ref{tab:structural-metrics-chunk8} shows that MID and Hoyer sparsity pass the test in the higher-is-better direction. The remaining metrics fail to consistently separate the two groups across tasks. In particular, the pause ratio fails on Square and Kitchen despite its strong correlations with chunking effectiveness.

\section{Experimental Details}
\label{app:experimental_details}
\paragraph{Codebase.}
We conduct our experiments on action chunking effectiveness using the Robomimic codebase\footnote{\url{https://github.com/ARISE-Initiative/robomimic}}.

\paragraph{Policy architecture.}
All chunking variants use the same UNet-based diffusion policy in Robomimic (\texttt{algo\_name = diffusion\_policy}), with a 1D temporal UNet backbone ~\citep{10.1007/978-3-319-24574-4_28}.
The UNet configuration is fixed across experiments: diffusion-step embedding dimension \(256\), channel widths \([256, 512, 1024]\), kernel size \(5\), and group normalization with \(8\) groups.
We use EMA on policy parameters with power \(0.75\).
For diffusion training/inference, we use DDPM~\citep{DDPM} with 100 train timesteps and 100 inference timesteps, squared-cosine beta schedule (\texttt{squaredcos\_cap\_v2}), clipped samples, and \(\epsilon\)-prediction.

\paragraph{Observation/action setup.}
We use low-dimensional state observations (no RGB/depth/scan for the main Robosuite tasks), with frame stacking of 2 and observation horizon \(H_o=2\).
Action outputs are predicted autoregressively in chunks; training sequence length is set equal to prediction horizon (\(\texttt{seq\_length}=H_p\)).

\paragraph{Optimizer and training schedule.}
We use AdamW ~\citep{loshchilov2018decoupled}with cosine learning-rate scheduling.
The base learning rate is \(1\times10^{-4}\), warmup is 500 steps, and L2 regularization coefficient is \(1\times10^{-6}\) (as configured in Robomimic templates).
Batch size is 100 and training runs for 2000 epochs per configuration.
Other optimization hyperparameters are left at framework defaults.

\paragraph{Rollout evaluation during training.}
Rollout evaluation is enabled throughout training.
For each evaluation point, we run \(n=50\) episodes, with \texttt{terminate\_on\_success=True}.
For Lift/Can/Square experiments, rollout horizon is 400.
Evaluation is logged every 50 epochs (via \texttt{rollout.rate=50}).

\paragraph{Seeds and reported metric.}
Each \((\text{task}, \text{dataset}, H_p, H_e)\) configuration is trained with 3 random seeds (\(0,1,2\)).
For paper tables/plots, we follow the same post-processing used in our scripts: for each run, we average the \emph{last 10} logged rollout-success values; then we report mean and standard deviation of these per-run values across the 3 seeds.

\paragraph{Compute resources.}
Experiments are run on NVIDIA RTX 3090 GPUs.
Each run uses approximately 2\,GB GPU memory.
Per-run wall-clock time ranges from roughly 1 to 2.5 days, depending on chunking configuration; notably, smaller chunking horizons are slower in our implementation.

\section{Dataset Details}
\label{app:dataset_details}

\paragraph{Tasks.}
\rev{We use the Robomimic low-dimensional manipulation tasks Lift, Can, and Square, with end-effector delta-pose control, and Franka Kitchen (\texttt{kitchen-complete}), with joint-velocity control.}

\paragraph{Successful-trajectory protocol.}
All datasets used in our chunking analysis are built from \emph{successful trajectories only}.
This avoids conflating chunking effects with failure-heavy behavior modes.

\paragraph{Human datasets (PH, MH).}
For PH and MH, we use the full available successful dataset for each task.

\paragraph{RL-derived datasets (MG, PPO, FQL).}
To keep dataset scale comparable to PH/MH, we use 300 successful trajectories for each RL-derived dataset:
\begin{itemize}
\item \textbf{MG(SAC):} the original collected pool contains \(>1000\) trajectories and includes failures; we first filter successful trajectories, then randomly sample 300.
\item \textbf{PPO:} we train PPO with Stable-Baselines3 ~\citep{stable-baselines3}, then collect successful rollouts from the last 5 checkpoints (60 successful rollouts per checkpoint, total 300).
\item \textbf{QC-FQL/FQL/RLPD:} The training of these algorithms is based on the Q-Chunking 
codebase\footnote{\url{https://github.com/ColinQiyangLi/qc}} and follows its experimental setup. We collect successful rollouts from the last five checkpoints, with 60 successful rollouts per checkpoint, yielding 300 trajectories in total.
\end{itemize}
\rev{\paragraph{Franka Kitchen datasets.} The human dataset is the D4RL \texttt{kitchen-complete} dataset (19 demonstrations). For QC-FQL and RLPD, we collect 19 fully successful trajectories from the last checkpoint of each agent, matching the number of human demonstrations.}

\section{Definitions of Other Structural Properties}
\label{app:other-metrics}
\rev{This section gives the formal definitions of the four structural properties compared with activity sparsity in Section~\ref{subsec:other-sp}.}

\paragraph{Trajectory incoherence.}
Trajectory incoherence describes how much actions change over a fixed temporal interval. We measure it using the normalized $k$-step action difference:
\begin{compactequation}
D(k) = \mathbb{E}_{i,t}\!\left[\left\lVert \mathbf{a}^{(i)}_{t+k} - \mathbf{a}^{(i)}_t \right\rVert_2\right],
\qquad
\bar{D}= \frac{D(k)}{\mathbb{E}_{i,t}\!\left[\left\lVert \mathbf{a}^{(i)}_t \right\rVert_2\right]}.
\end{compactequation}

The numerator averages over all valid timestep pairs within trajectories, while the denominator averages over all timesteps in the dataset. This normalization expresses temporal differences relative to the average action magnitude. We use $k=8$, with lower values of $\bar{D}$ indicating lower trajectory incoherence.

\paragraph{Trajectory diversity.}
Trajectory diversity describes how action sequences differ across demonstrations. We linearly resample each trajectory along each action dimension to a common length $T_0=100$, then compute the average pairwise distance:
\begin{compactequation}
d(i,j) = \frac{1}{T_0}\sum_{t=1}^{T_0}\left\lVert \tilde{\mathbf{a}}^{(i)}_t - \tilde{\mathbf{a}}^{(j)}_t \right\rVert_2,
\qquad
Dist. = \frac{2}{N(N-1)}\sum_{1\leq i<j\leq N}d(i,j),
\end{compactequation}
where $\tilde{\mathbf{a}}^{(i)}_t$ denotes the resampled action. Lower Dist. values indicate lower trajectory diversity.

\paragraph{Temporal sparsity.}
Temporal sparsity describes how frequently overall action activity is near zero. We measure it using the pause ratio, defining a timestep as idle when the root-mean-square action magnitude falls below $\epsilon_{\mathrm{pause}}=0.05$:
\begin{compactequation}
\mathrm{Pause} = \frac{1}{\sum_{i=1}^{N}T_i}\sum_{i=1}^{N}\sum_{t=1}^{T_i}\mathbb{I}\!\left(\frac{\left\lVert \mathbf{a}^{(i)}_t \right\rVert_2}{\sqrt{D}} < \epsilon_{\mathrm{pause}}\right).
\end{compactequation}
The ratio is computed over all timesteps in the dataset, with higher values indicating greater temporal sparsity.

\paragraph{Chunk-space complexity.}
Chunk-space complexity describes the effective dimensionality of variation among action chunks. We form sliding windows of length $k=8$ within each trajectory and flatten each window into a vector $\mathbf{x}^{(i)}_t=[(\mathbf{a}^{(i)}_t)^\top,\ldots,(\mathbf{a}^{(i)}_{t+k-1})^\top]^\top \in \mathbb{R}^{kD}$. We pool and center these vectors, compute the eigenvalues $\lambda_j$ of their sample covariance matrix, and calculate its effective rank~\citep{roy2007effective}:
\begin{compactequation}
\mathrm{Rank} = \exp\!\left(-\sum_{j:\lambda_j>0}p_j\log p_j\right),
\qquad
p_j = \frac{\lambda_j}{\sum_{\ell}\lambda_{\ell}}.
\end{compactequation}
Lower effective rank indicates that variation among action chunks is concentrated in fewer directions, corresponding to lower chunk-space complexity.

\section{ACT Experiments}
\label{app:act}
\rev{To test whether the human--RL gap depends on the policy class, we train ACT~\citep{zhao2023learning} (CVAE transformer with 4 encoder and 7 decoder layers, hidden size 256, KL weight 10) on the same low-dimensional observations (two-frame history) and native delta end-effector actions without normalization as Diffusion Policy. Each model is trained for $200$k steps at batch size $100$, matching the $2000$ epochs $\times$ $100$ steps of Diffusion Policy, and one model is trained per prediction horizon $H_p\in\{4,16\}$, with the execution horizon set at evaluation. We evaluate with the same corrected reset, $50$ episodes and horizon $400$, and report the mean over the last 10 checkpoints (every $5$k steps from $155$k to $200$k), with mean and standard deviation over three seeds.}

\begin{table}[H]
\centering
\caption{\rev{ACT success rate (\%) and $\Delta_{16}=\mathrm{SR}(16,8)-\mathrm{SR}(4,2)$ (percentage points), mean $\pm$ std over three seeds.}}
\label{tab:act}
\small
\begin{tabular}{llccc}
\toprule
Task & Data & $\mathrm{SR}(4,2)$ & $\mathrm{SR}(16,8)$ & $\Delta_{16}$ \\
\midrule
Can & MH (human) & $79.0 \pm 4.0$ & $96.1 \pm 1.7$ & $+17.1 \pm 2.6$ \\
Can & MG (SAC) & $45.0 \pm 3.6$ & $18.9 \pm 0.5$ & $-26.1 \pm 4.1$ \\
Square & MH (human) & $30.8 \pm 4.7$ & $51.8 \pm 1.9$ & $+21.0 \pm 3.6$ \\
Square & RLPD & $71.5 \pm 1.9$ & $41.7 \pm 1.8$ & $-29.9 \pm 2.9$ \\
\bottomrule
\end{tabular}
\end{table}

\rev{As with Diffusion Policy, the loss on RL data comes mainly from the execution horizon: evaluating the $H_p=16$ models with $H_e=2$ (seed 0) gives $40.4\%$ on Can MG and $68.6\%$ on Square RLPD, close to their $(4,2)$ success rates.}

\section{Image-Based Diffusion Policy}
\label{app:image}
\rev{To test whether the human--RL gap depends on the observation modality, we train Diffusion Policy from images on Can MH and Can MG (SAC). We render $84\times84$ agentview and eye-in-hand images from the simulator states stored in each dataset, so the trajectories are identical to those of the low-dimensional experiments. The policy observes both cameras together with the end-effector position, orientation, and gripper state (no object state), using the standard Robomimic image encoder (ResNet-18 with spatial-softmax pooling, 32 keypoints, 64-dimensional features, random $76\times76$ crops, and GroupNorm in place of BatchNorm). Training and evaluation follow the low-dimensional protocol: 2000 epochs of 100 steps at batch size 100, corrected reset, 50 episodes with horizon 400, and the mean of the last 10 evaluations. Seed 0 used robosuite 1.5.2 and MuJoCo 3.4.0, whereas seeds 1 and 2 were run on a second machine with robosuite 1.5.1 and MuJoCo 3.2.3.}

\begin{table}[H]
\centering
\caption{\rev{Image-based Diffusion Policy on Can: success rate (\%) and $\Delta_{16}=\mathrm{SR}(16,8)-\mathrm{SR}(4,2)$ (percentage points), mean $\pm$ std over three seeds.}}
\label{tab:image}
\small
\begin{tabular}{lccc}
\toprule
Data & $\mathrm{SR}(4,2)$ & $\mathrm{SR}(16,8)$ & $\Delta_{16}$ \\
\midrule
MH (human) & $86.1 \pm 2.4$ & $93.8 \pm 1.6$ & $+7.7 \pm 0.8$ \\
MG (SAC) & $50.7 \pm 0.9$ & $20.9 \pm 8.0$ & $-29.8 \pm 7.5$ \\
\bottomrule
\end{tabular}
\end{table}

\section{Structural Inactivity and Open-Loop Deviation: Details}
\label{app:mechanism}
\rev{\paragraph{Structural inactivity.} For each trajectory and action dimension, we find each maximal stretch of consecutive steps with $|a_{t,d}|<\epsilon=0.05$ (the MID threshold) and report the share of inactive entries whose stretch lasts at least 8 steps, the length of one chunk with $H_e=8$. Robomimic uses the six motion dimensions and Kitchen all nine dimensions, as for MID.}

\begin{table}[H]
\centering
\caption{\rev{Share of inactive entries whose dimension stays inactive for at least one full chunk (8 consecutive steps).}}
\label{tab:structural-all}
\small
\begin{tabular}{llcc}
\toprule
Task & Dataset & MID & Inactive for a full chunk \\
\midrule
Lift & PH / MH (human) & $2.78$ / $3.60$ & $76\%$ / $82\%$ \\
Lift & PPO / MG (RL) & $0.10$ / $0.17$ & $0\%$ / $0\%$ \\
Can & PH / MH (human) & $1.91$ / $2.94$ & $75\%$ / $81\%$ \\
Can & FQL / MG (RL) & $2.46$ / $0.22$ & $73\%$ / $0\%$ \\
Square & PH / MH (human) & $2.49$ / $3.16$ & $79\%$ / $81\%$ \\
Square & QC-FQL / RLPD (RL) & $2.09$ / $0.24$ & $20\%$ / $0\%$ \\
Kitchen & Complete (human) & $2.50$ & $69\%$ \\
Kitchen & QC-FQL / RLPD (RL) & $2.21$ / $0.44$ & $9\%$ / $0\%$ \\
\bottomrule
\end{tabular}
\end{table}

\rev{\paragraph{Open-loop deviation diagnostic.} For each dataset we train one Diffusion Policy with $H_p=16$ (seed 0, same protocol as the main experiments, saving the final checkpoint) and roll it out with $H_e=8$ for 50 episodes. At open-loop step $k\in\{0,\dots,7\}$ of every executed chunk, we draw $M=8$ fresh plans from the current state with the same policy (not executed) and record $d_k=\frac1M\sum_j\lVert a^{\mathrm{exec}}_k-\hat a^{(j)}\rVert_2$ over the six motion dimensions, where $\hat a^{(j)}$ is the first action of the $j$-th replan, together with the policy's own sampling spread $s_k$, the mean pairwise distance among the $M$ replans. At $k=0$, $d_0\approx s_0$ by construction. We also record per-dimension deviations, split by whether each executed action is active ($|a|\geq 0.05$). Success rates of these single-seed models at $(16,8)$ are $96\%$ (Can MH), $14\%$ (Can MG), $84\%$ (Square MH) and $58\%$ (Square RLPD), consistent with the main results.}

\section{Pooled Within-Task Correlation}
\label{app:pooled}
\rev{The within-task Spearman correlations in Table~\ref{tab:spearman-metrics} each rest on three or four datasets. To use all datasets jointly while preventing differences in task difficulty from driving the result, we subtract each task's mean from both MID and $\Delta_{16}$ and correlate the residuals across all 15 datasets. This gives Pearson $r=0.76$ and Spearman $\rho=0.86$ for MID, and $r=0.70$, $\rho=0.79$ for Hoyer sparsity. For significance, we enumerate all $4!^3\cdot 3!=82{,}944$ permutations of $\Delta_{16}$ within tasks, and the one-sided permutation $p$-value is below $10^{-4}$ for MID and $4\times10^{-4}$ for Hoyer sparsity.}

\end{document}